\documentclass[lettersize,journal]{IEEEtran}
\usepackage{amsmath,amsfonts}
\usepackage{algorithmic}
\usepackage{array}
\usepackage[caption=false,font=normalsize,labelfont=sf,textfont=sf]{subfig}
\usepackage{textcomp}
\usepackage{stfloats}
\usepackage{url}
\usepackage{verbatim}
\usepackage{graphicx}
\usepackage{multirow}
\usepackage{color, xcolor}
\usepackage{soul}
\usepackage{colortbl}
\usepackage{float}
\usepackage{booktabs}
\usepackage{fontawesome}
\usepackage{hyperref}
\usepackage{makecell}

\usepackage{subfig}

\def\BibTeX{{\rm B\kern-.05em{\sc i\kern-.025em b}\kern-.08em
    T\kern-.1667em\lower.7ex\hbox{E}\kern-.125emX}}
\usepackage{balance}
\begin{document}
\title{FlexVAD: Flexible Video Anomaly Detection\\ with a Mixture of Anomaly Experts \\ 
}

\author{Xiaohao Peng\IEEEauthorrefmark{1}, Bingcan Chen\IEEEauthorrefmark{1}, Chong Wang\textsuperscript{\faEnvelope}, ~\IEEEmembership{Member,~IEEE}, Jiazhen Xu, Yuanbin Qian, Bolin Zhang and Jiangbo Qian
\thanks{

This work was supported by the Zhejiang Provincial Natural Science Foundation (LMS26F030012, ZCLQN25F0207), the Ningbo Municipal Natural Science Foundation of China (No. 2022J114), National Natural Science Foundation of China (No. 62271274), Ningbo S\&T Project (No.2024Z004), the National Science and Technology Major Project (No.2020AAA0107300) and Ningbo Major Research and Development Plan Project (No.2023Z225).

X. Peng and C. Wang are with the Merchants’ Guild Economics and Cultural Intelligent Computing Laboratory, Ningbo University, Ningbo, China. 
E-mail: \href{mailto:2311100086@nbu.edu.cn}{2311100086@nbu.edu.cn}; \href{mailto:wangchong@nbu.edu.cn}{wangchong@nbu.edu.cn};

B. Chen, J. Xu, Y. Qian, and J. Qian are with Ningbo University, Ningbo, China. 
E-mail:
\href{mailto:2511100074@nbu.edu.cn}{2511100074@nbu.edu.cn}; 
\href{mailto:2311100314@nbu.edu.cn}{2311100314@nbu.edu.cn}; 
\href{mailto:2311100301@nbu.edu.cn}{2311100301@nbu.edu.cn}; 
\href{mailto:zhangbolin@nbu.edu.cn}{zhangbolin@nbu.edu.cn}; 
\href{mailto:qianjiangbo@nbu.edu.cn}{qianjiangbo@nbu.edu.cn}.

\IEEEauthorrefmark{1} These authors contributed equally to this work and should be considered co-first authors.

\faEnvelope \ Corresponding Author: Chong Wang.
}}

\markboth{Journal of \LaTeX\ Class Files,~Vol.~18, No.~9, September~2020}%
{How to Use the IEEEtran \LaTeX \ Templates}

\maketitle

\begin{abstract}
Video anomaly detection (VAD) in real-world scenarios faces significant challenges due to diverse anomaly types, complex scene dynamics, and the scarcity of detailed annotations.
However, most closed-set methods struggle to generalize to unseen anomalies, while open-set approaches often sacrifice discriminative power for flexibility, leading to suboptimal performance in known anomaly cases. 
Therefore, robust VAD systems must perform reliably across both closed-set and open-set conditions, despite limited labeled data and diverse anomaly types. 
To this end, we propose \textbf{FlexVAD}, a novel weakly supervised framework that unifies generalization and specialization through effective multi-modal fusion and expert-guided learning.
At the core of FlexVAD is a Mixture of Anomaly Experts (MoAE), which employs a group of specialized expert classifiers to capture diverse anomaly patterns and dynamically fuses their predictions for robust scoring. 
To facilitate adaptive expert routing, we introduce a Semantic Guidance Module (SGM) that distills semantic priors from a language-guided anomaly caption bank using a semantic alignment loss, enabling context-aware expert selection even for novel anomalies. 
Additionally, a Dual-Attention Integration module (DAI) is designed to enhance multi-modal representation by jointly modeling visual and textual cues through bidirectional cross-attention and self-attention mechanisms.
Comprehensive experiments on UCF-Crime, XD-Violence and UBnormal show the effectiveness of FlexVAD on both closed-set and open-set scenarios,
highlighting it as a generalizable solution for video anomaly detection.
\end{abstract}

\begin{IEEEkeywords}
Video anomaly detection, Weakly-supervised, Mixture of experts, Semantic alignment
\end{IEEEkeywords}

\section{Introduction}
\IEEEPARstart{V}{ideo} anomaly detection (VAD) focuses on detecting behaviors in video streams that diverge from normal patterns, serving as a critical task in computer vision. The rapid increase of surveillance cameras has heightened the need to identify anomalous events in extensive video data, posing a significant challenge.
Early research mainly explored unsupervised~\cite{tao2024feature} and semi-supervised~\cite{li2020spatial} paradigms that learn normal patterns from normal-only videos and detect deviations as anomalies. However, these methods often suffer from overfitting to limited normal scenarios and show limited generalization in complex real-world environments. 

To address the annotation bottleneck, Weakly Supervised Video Anomaly Detection (WSVAD) has emerged as a practical alternative that balances annotation cost and detection accuracy. 
WSVAD methods~\cite{huang2025multimodal, shi2023abnormal} learn from video-level labels to produce frame-level anomaly scores, enabling temporal localization with minimal annotation.
As the field has advanced, recent methods~\cite{chen2023tevad, wu2024vadclip, meng2025audio} have begun exploring multi-modal learning to enhance WSVAD performance. 
They integrate textual semantics such as language-based descriptions, enabling multi-modal understanding of visual scenes and improving anomaly detection accuracy.

\begin{figure}[!t]
    \centering
    \includegraphics[width=1\linewidth]{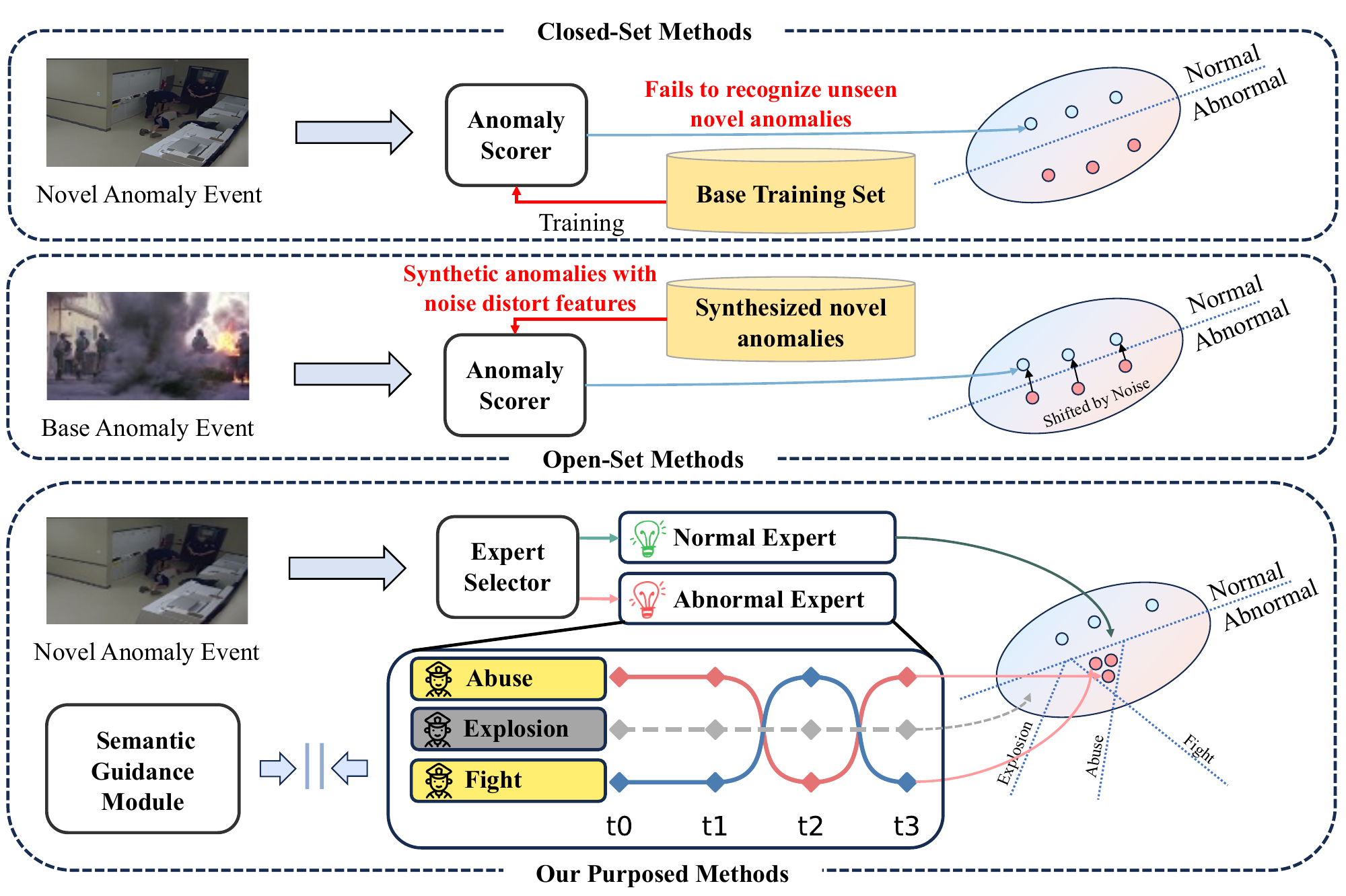}
    \caption{Comparison of methods across closed-set and open-set scenarios in video anomaly detection, highlighting the weaknesses of conventional approaches and the balanced performance of our method.}
    \label{fig:first}
\end{figure}

Despite the progress in weakly supervised video anomaly detection (WSVAD), a key challenge remains in bridging the gap between learning from limited, type-specific instances and generalizing to unseen anomalies. While existing closed-set methods excel in detecting anomalies similar to those seen during training, they struggle with semantically distinct or unseen anomalies, leading to performance drops in open-set scenarios, as shown in Fig.~\ref{fig:first}.
On the other hand, open-set anomaly detection methods aim to improve generalization for unseen anomalies, but they often suffer from a performance decline compared to closed-set methods. This trade-off occurs because open-set models prioritize broad coverage over discriminative power. Techniques like OVVAD~\cite{wu2024open} use generative models to synthesize novel anomalies, but this process introduces uncontrollable noise, degrading performance on known categories (Fig.~\ref{fig:first}). Thus, addressing the trade-off between generalization and localization accuracy remains a major challenge.
 
To tackle the challenge of balancing generalization and accuracy in video anomaly detection, we propose FlexVAD, a flexible framework that utilizes a mixture of anomaly experts with dynamic expert selection. 
It is based on a two-stage training process, which ensures strong performance in both closed-set and open-set scenarios.
In the first stage, specialized anomaly experts are trained using bidirectional integrated visual cues and textual information, effectively detecting known anomalies and laying the foundation for the second stage.
In the second stage, a Dynamic Expert Selector (DES) leverages semantic cues to dynamically select the most relevant experts for each temporal segment, improving generalization to novel, unseen anomalies.
It allows our FlexVAD to maintain high accuracy on known categories while adapting flexibly to novel events, addressing the balance challenge. 



Our proposed FlexVAD significantly advances the state-of-the-art in weakly supervised video anomaly detection. Extensive experiments demonstrate its superior performance and generalization capabilities 
on challenging benchmarks, including UCF-Crime, XD-Violence, and UBnormal, under both close-set and open-set settings. 
The main contributions of this work are as follows:
\begin{enumerate}
\item The semantic guided Mixture of Anomaly Experts (MoAE) is introduced to form a novel flexible VAD framework, namely FlexVAD, which can effectively handle both closed-set and open-set scenarios. Category-specific anomaly experts are trained and inferred with dynamic expert selection,
allowing it to adaptively handle both known and unseen anomalies by leveraging context-aware guidance and flexible expert collaboration.
\item The Dual-Attention Integration (DAI) module is designed to improve anomaly detection by seamlessly merging visual and textual features. This is achieved through specially crafted cross-attention and self-attention mechanisms, which work together to identify a wide range of anomalous patterns more effectively.
\end{enumerate}

\section{Related Work}
\subsection{Closed-Set Video Anomaly Detection.}
Closed-set video anomaly detection (VAD) assumes that anomaly types in testing are predefined and represented in the training data, focusing on detecting known anomalous patterns. 

Sultani et al.~\cite{sultani2018real} pioneered the MIL ranking framework, which was subsequently advanced by RTFM~\cite{tian2021weakly} via feature magnitude learning and UR-DMU~\cite{zhou2023dual} through dual memory banks for prototype separation. 
IMADS~\cite{chang2026imads} used Bayesian optimization to fuse predictions from visual and textual models.

Recently, methods like CLIP-TSA~\cite{joo2023clip} and VadCLIP~\cite{wu2024vadclip} have adopted CLIP to leverage vision-language alignment. 
MPFork~\cite{li2026mpfork} combined frame prediction with image-text semantic consistency and temporal attention. 
Despite these advances in representation learning, generalizing from observed anomaly patterns to unseen anomaly categories remains a key challenge for closed-set VAD. 

\subsection{Open-Set Video Anomaly Detection}
Open-set VAD addresses the challenge of detecting anomalies unseen during training, a critical requirement for real-world surveillance where anomaly types are unbounded.
Acsintoae et al.~\cite{acsintoae2022ubnormal} established the benchmark for this task. Subsequent works have explored various paradigms: Zhu et al.~\cite{zhu2022towards} utilized uncertainty estimation via evidential deep learning; Wu et al.~\cite{wu2024open} proposed a decoupled detection-classification framework; while recent state-of-the-art methods like PLOVAD~\cite{xu2025plovad} and Anomize~\cite{li2025anomize} leverage Vision-Language Models (VLMs) to match visual features with open-vocabulary text descriptions.

In contrast to these holistic approaches, our FlexVAD adopts a compositional strategy via a Mixture of Anomaly Experts (MoAE). Instead of learning a single shared representation, we train specialized experts for known patterns. During inference, our semantics-guided selector dynamically recombines these experts, effectively describing unseen anomalies as a combination of known attributes.

\begin{figure*}[!t]
    \centering
    \includegraphics[width=1\textwidth]{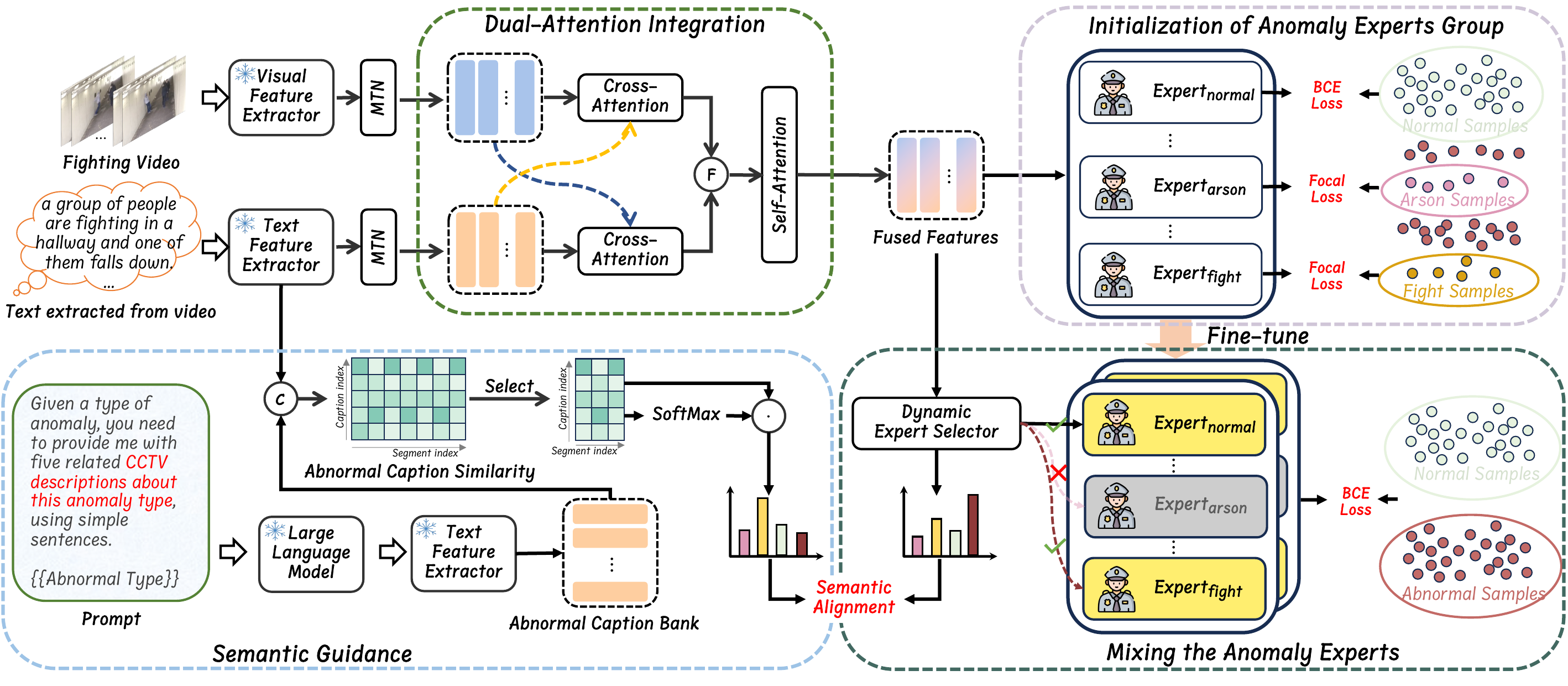}
    \caption{Overview of the proposed FlexVAD, a two-stage framework for weakly supervised video anomaly detection. 
    The input video is first segmented and encoded into visual and text features. 
    These are fused via the the Dual-Attention Integration module (DAI) to form rich segment representations. 
    In the \emph{Initializing an Anomaly Experts Group} stage (upper part), the Mixture of Anomaly Experts (MoAE) is trained with focal loss. 
    In the \emph{Mixing the Anomaly Experts} stage (lower part), a Dynamic Expert Selector (DES), guided by the Semantic Guidance Module (SGM), learns to assign segments to appropriate experts.}
    \label{fig:main_figure}
\end{figure*}




\subsection{Mixture of Experts}
Mixture of Experts (MoE)~\cite{jacobs1991adaptive} combines multiple specialized experts with a gating network that selects or weights them to produce the final output, enabling flexible modeling of complex data distributions. 
GShard~\cite{lepikhin2020gshard} integrates MoE into Transformer feedforward layers in both encoder and decoder, scaling to billion-parameter multilingual models and achieving state-of-the-art machine translation.

Recently, MoE architectures have seen significant advances and adoption in Large Language Models. For instance, Mixtral-8x7B~\cite{jiang2024mixtral} utilizes a sparse MoE strategy where each token activates only a small subset of experts, thus balancing computational cost and model capacity.

While GS-MoE~\cite{amicantonio2025mixture} pioneered the MoE architecture in WSVAD, it relies on visual-based routing guided by Temporal Gaussian Splatting (TGS). Specifically, its gate model integrates category-specific expert outputs with coarse anomaly-aware visual features through bidirectional cross-attention, without explicit language-derived supervision for expert assignment. This restricts its generalization in open-set scenarios, as it can only route unseen anomalies based on visual similarity to trained classes. In contrast, FlexVAD fundamentally shifts the routing paradigm from visual matching to semantic alignment. By introducing a Semantic Guidance Module and Semantic Alignment Loss, we explicitly align expert selection with linguistic concepts derived from LLMs. This allows FlexVAD to handle open-set anomalies via compositional reasoning—dynamically activating a combination of known experts to characterize unseen events based on semantic attributes rather than just visual motion patterns.

\section{Methodology}
The overall architecture of FlexVAD is illustrated in Fig.~\ref{fig:main_figure}. 
We first define the problem setting and preliminaries in Section~\ref{sec:preliminary}. 
Visual and textual features are then fused via the Dual-Attention Integration module (DAI) detailed in Section~\ref{sec:daim}. 
The core of our framework, the Mixture of Anomaly Experts (MoAE), is established through expert initialization (Section~\ref{sec:moae_init}) and refined via a semantic-guided routing strategy (Section~\ref{sec:moae_refine} and \ref{sec:sgm}) to enable robust generalization. 
Finally, the inference procedure is outlined in Section~\ref{sec:inference}.

\subsection{Preliminary}
\label{sec:preliminary}

We follow the standard multiple instance learning (MIL) setup for weakly supervised video anomaly detection. The dataset consists of videos $\mathcal{V}$ with binary video-level labels $y \in \{0, 1\}$, where $y = 0$ indicates a normal video and $y = 1$ indicates the presence of at least one abnormal segment.
Each video $\mathcal{V}$ with $f$ frames is divided into $T = \lceil f / t \rceil$ segments $\mathcal{S} = \{ S_i \}_{i=1}^{T}$, where each segment contains $t$ consecutive frames.
The goal is to learn a scoring function that assigns an anomaly score to each frame in a video.

Following standard practice in weakly supervised VAD, we extract visual representations for each segment using the CLIP~\cite{radford2021learning} Vision Encoder, which is pre-trained on large-scale image–text pairs.  
For a video with segments $\mathcal{S}$, this step yields a visual feature  
$
  \mathbf{V} \in \mathbb{R}^{T \times d_v},
$  
where $d_v$ denotes the dimensionality of the visual features.
Meanwhile, corresponding semantic context is obtained by generating captions for each segment via the SwinBERT video-captioning model~\cite{lin2022swinbert} and subsequently encoding them with SimCSE~\cite{gao2021simcse}.  
The resulting textual feature is denoted as  
$
  \mathbf{T} \in \mathbb{R}^{T \times d_t},
$ 
where $d_t$ represents the text-feature dimension.

Following our baseline, we adopt Multi-Scale Temporal Network (MTN)~\cite{tian2021weakly} to independently integrate temporal information within each modality.
Specifically, we apply $\mathrm{MTN}_{\text{vision}}$ and $\mathrm{MTN}_{\text{text}}$ to capture temporal patterns in the visual and textual features, respectively.
Each module models multi-scale temporal patterns by aggregating contextual information over different temporal resolutions.
The temporally refined features are computed as,
\begin{align}
  \bar{\mathbf{V}} &= \mathrm{MTN}_{\text{vision}}(\mathbf{V}) \in \mathbb{R}^{T \times d_v},\\
  \bar{\mathbf{T}} &= \mathrm{MTN}_{\text{text}}(\mathbf{T})   \in \mathbb{R}^{T \times d_t},
\end{align}
where $ \bar{\mathbf{V}} \in \mathbb{R}^{T \times d_v} $ and $ \bar{\mathbf{T}} \in \mathbb{R}^{T \times d_t} $ are the processed visual and textual features, respectively, after applying the MTNs.


\subsection{Dual-Attention Integration Module}
\label{sec:daim}
The robust temporal representations from MTNs lay a strong foundation for anomaly detection. 
To further extend its capability by capturing complementary semantic cues across both modalities, we introduces the the Dual-Attention Integration module (DAI), which leverages bidirectional cross-attention to fuse visual and text features, enhancing the detection of diverse anomaly patterns. 
This module corresponds to the green-shaded region in Fig.~\ref{fig:main_figure}. 
DAI consists of two cross-attention layers that exchange information between the visual and textual modalities. The visual feature refined by textual context, denoted as $\hat{\mathbf{V}}$, is computed as,
\begin{align}
    \hat{\mathbf{V}} &= softmax\left( \frac{\mathcal{F}_q(\bar{\mathbf{V}}) \cdot \mathcal{F}_k(\bar{\mathbf{T}})^\top}{\sqrt{D}} \right) \cdot \mathcal{F}_v(\bar{\mathbf{T}}),
\end{align}
while the textual feature enhanced by visual cues, $\hat{\mathbf{T}}$, is obtained by
\begin{align}
    \hat{\mathbf{T}} &= softmax\left( \frac{\mathcal{F}_q(\bar{\mathbf{T}}) \cdot \mathcal{F}_k(\bar{\mathbf{V}})^\top}{\sqrt{D}} \right) \cdot \mathcal{F}_v(\bar{\mathbf{V}}).
\end{align}
where  $\mathcal{F}_q(\cdot), \mathcal{F}_k(\cdot)$, and $\mathcal{F}_v(\cdot)$ are linear projection functions, and $D$ is a scaling factor equal to the feature dimension.

Within our proposed DAI, the text-enhanced visual features $\hat{\mathbf{V}}$ and visual-enhanced text features $\hat{\mathbf{T}}$ are further fused to create a unified representation $\hat{\mathbf{X}} \in \mathbb{R}^{T \times d_f}$, where $d_f$ denotes the dimensionality of the fused features. Specifically, $\hat{\mathbf{X}}$ is obtained by either concatenating $\hat{\mathbf{V}}$ and $\hat{\mathbf{T}}$ along the feature dimension, or by element-wise multiplication, depending on the fusion strategy used.
To refine this fused feature and emphasize anomaly-relevant information, a self-attention mechanism is followed,
\begin{align}
    \mathbf{X} &= softmax\left( \frac{\mathcal{F}_q(\hat{\mathbf{X}}) \cdot \mathcal{F}_k(\hat{\mathbf{X}})^\top}{\sqrt{D}} \right) \cdot \mathcal{F}_v(\hat{\mathbf{X}}),
\end{align}

\subsection{Initialization of Anomaly Experts Group}
\label{sec:moae_init}
Building on the fused dual-modal features $\mathbf{X}$ from DAI, we introduce the Mixture of Anomaly Experts (MoAE) to address the semantic diversity of anomalies in both closed-set and open-set settings. To effectively train this architecture, we adopt a two-stage training strategy, i.e. \emph{Initializing an Anomaly Experts Group} and \emph{Mixing the Anomaly Experts}.

In the \emph{initialization stage}, illustrated in the upper part of Fig.~\ref{fig:main_figure}, we construct an Anomaly Experts Group (AEG) by instantiating a normal expert and a set of specific anomaly experts, denoted as $\mathcal{E} = \{ E_l(\cdot)\}_{l=1}^L$, where $L$ is the number of anomaly classes observed during training. Each anomaly expert $E_l$ is trained to specialize in detecting a particular type of abnormal event, while the normal expert learns to characterize normal behavioral patterns.
This stage lays the foundation for the subsequent Mixing the Anomaly Experts stage by enabling each expert to capture semantically distinct anomaly characteristics, thereby supporting more accurate and flexible expert selection.

Each expert $E_l$ takes the fused features $\mathbf{X}$ as input and outputs its corresponding confidence score for each segment:
\begin{equation}
    \mathbf{s}_l = E_l(\mathbf{X}),
\end{equation}
where $s_l \in \mathbb{R}^{T \times 1}$ represents the confidence scores across all $T$ segments for the $l$-th expert classifier. To focus on the most confident anomalies, we apply a Top-K selection mechanism:
\begin{equation}
    \mathbf{s}_l^{\text{top}} ={Top}_K(\mathbf{s}_l),
\end{equation}
where $\mathbf{s}_l^{\text{top}} \in \mathbb{R}^{K \times 1}$ denotes the scores of the top-$K$ segments that the $l$-th expert considers most anomalous and $Top_K(\cdot)$ denotes the selection of the $K$ highest values from the given segment-level predictions.
For anomaly experts, the scarcity of anomalous segments—particularly those tied to specific anomaly types, such as shootings—poses a significant challenge for standard binary classification. 
This issue stems from two key factors: the overwhelming predominance of normal samples and the inherent rarity of specific anomaly types that each expert is designed to detect. 
To address this imbalance, we adopt focal loss~\cite{lin2017focal}, which reduces the influence of easily classified negative samples and emphasizes hard, informative positive samples, thereby enhancing the discriminative capability of each anomaly expert. 
The training loss for these anomaly experts is defined as follows,
\begin{align}
\label{for:loss_expert}
    \mathcal{L}_{\text{expert}} &= \sum_{l=1}^L \sum_{i=1}^K \mathcal{F}_{fl}(s_l^{\text{top}}(i), \hat{y}), \\
    \mathcal{F}_{fl}(x, y) &=
    \begin{cases}
        - (1 - x)^\gamma \log(x), & \text{if } y = 1, \\
        - x^\gamma \log(1 - x), & \text{if } y = 0,
    \end{cases}
\end{align}
where $\mathbf{s}_l^{\text{top}}(i)$ denotes the $i$-th element of $\mathbf{s}_l^{\text{top}} $, $\hat{y} = 1$ if the segment corresponds to the anomaly type that the $l$-th expert is specialized in detecting (e.g., both are labeled as "car accident"), $\gamma$ is a hyperparameter controlling the focus on hard examples, and $\mathcal{F}_{fl}(\cdot)$ denotes the focal loss function.

In parallel, we train the normal expert to distinguish normal patterns using video-level labels. Following prior work~\cite{sultani2018real, chen2023tevad}, we employ a Multiple Instance Learning (MIL) loss with binary cross-entropy. The anomaly score for a video $\bar{\mathbf{s}}$ is computed by averaging the top-$K$ anomaly scores,
\begin{align}
    \bar{\mathbf{s}} &= \frac{1}{K} \sum_{i=1}^K [Top_K(E_{\text{norm}}(\mathbf{X}))]_i,
\end{align}
where $E_{\text{norm}}(\mathbf{X}) \in \mathbb{R}^{T \times 1}$ is the normal expert’s output for $T$ segments. 
The MIL loss is defined as,
\begin{align}
    \label{for:mil}
    \mathcal{L}_{\text{MIL}} &= - \left( y \log(\bar{\mathbf{s}}) + (1 - y) \log(1 - \bar{\mathbf{s}}) \right),
\end{align}
where $y \in \{0, 1\}$ is the video-level label (0 for normal, 1 for abnormal). The total loss for Initialization stage combines the MIL and expert losses,
\begin{equation}
    \mathcal{L}_{\text{Init}} = \mathcal{L}_{\text{MIL}} + \theta \mathcal{L}_{\text{expert}},
\end{equation}
where $\theta$ is a hyperparameter balancing the two terms.

\subsection{Mixture of Anomaly Experts}
\label{sec:moae_refine}
Given an initialized Anomaly Experts Group, our FlexVAD proceeds to the stage of Mixing these Anomaly Experts as illustrated in the lower right part of Fig.~\ref{fig:main_figure}.
Since the initialization stage trains each expert independently, it lacks coordination across experts, limiting the model’s flexibility when handling diverse or unseen anomalies.
To enable cooperative expert inference, we introduce a Dynamic Expert Selector (DES) that learns to assign each video segment to the most relevant subset of anomaly experts, while based on its semantic and visual context captured by the fused dual-modal features $\mathbf{X}$.

To be specific, we freeze all parameters except for the anomaly experts $\mathcal{E}$ and the DES, ensuring stable training while focusing on optimizing expert selection and classification.
The DES plays a crucial role to determine which anomaly experts are selected according to the estimated assignment probabilities $p_{i,l}$ for $l$-th anomaly expert on $i$-th segment. It is implemented as a lightweight linear layer that predicts expert selection probabilities $\mathbf{p}_i = (p_{i,1}, \dots, p_{i,L})$ for the $i$-th segment, 
\begin{align}
\label{for:router_prob}
    \mathbf{p}_i &= softmax\left(\mathbf{W}_r \mathbf{X}_i^\top\right) \in \mathbb{R}^{L},
\end{align}
where $\mathbf{X}_i \in \mathbb{R}^{1 \times d_f}$ is the $i$-th row of $\mathbf{X}_i$, i.e. the fused feature of the $i$-th segment, $\mathbf{W}_r \in \mathbb{R}^{L \times d_f}$ is the DES’s weight matrix.

Noting that we treat the normal expert as a shared component, which provides a foundational score for each segment. This score is then combined with the outputs of the dynamically selected anomaly experts of the $K$ highest probabilities in $\mathbf{p}_i$. 
The indices of selected experts for the \textit{i}-th segment are collected in the subset $\mathcal{J}_i \subseteq \{1, \dots, L\}$.
The final anomaly score is then computed as a weighted combination of the normal expert and selected anomaly experts:
\begin{align}
\label{for:anomaly_score_moe}
    s_i &= \sigma\left( \alpha \cdot E_{\text{norm}}(\mathbf{X}_i) + \sum_{j \in \mathcal{J}_i} p_{i,j} \cdot E_j(\mathbf{X}_i) \right),
\end{align}
where $\sigma(\cdot)$ is the sigmoid function, 
$\alpha$ is a learnable scaling factor that adjusts the relative contributions of the normal expert.
The final anomaly scores $\mathbf{s} = \{ s_i \}_{i=1}^{T}$ are used to fine-tune the anomaly experts $\mathcal{E}$ and supervise the training of the DES through the MIL loss (Eq.~\ref{for:mil}).
Through this MIL loss, the model enables cooperative expert inference, rather than isolated predictions, allowing it to better generalize in both closed-set and open-set scenarios.



\subsection{Semantic Guided Expert Selection}
\label{sec:sgm}
It can be seen that our expert selector serves a similar role as the routing mechanism in traditional MoE. Its routing decisions are typically constrained only by the task-specific loss, without considering the semantic context of anomalies. 
To address this limitation, we introduce the Semantic Guidance Module (SGM) to guide the DES in aligning expert assignments with anomaly semantics. Such semantic cues are provided by the similarity between segment captions and a category-wise anomaly caption bank.
This language-driven supervision helps the selector learn semantically meaningful routing behavior, allowing the model to generalize more effectively in open-set scenarios by assigning even unseen anomalies to the most relevant experts.

Specifically, the anomaly caption bank is constructed by prompting a large language model to generate multiple concise and diverse natural-language descriptions for each anomaly category name (e.g., “shooting”, “road accident”, etc.). As shown in Fig.~\ref{fig:main_figure}, the template contains event-relevant captions such as “a vehicle flips over onto its side” to describe “road accident”.
Then, all generated captions are encoded using the same pre-trained text encoder used for segment captions, resulting in an anomaly caption bank embedding matrix $\mathbf{C} \in \mathbb{R}^{L \times M \times d_t}$, where $L$ is the number of anomaly types, $M$ is the number of captions per type, and $d_t$ is the embedding dimension.

Given $M$ captions for each of the $L$ anomaly types, we compute the cosine similarity between the $i$-th segment’s caption embedding $\mathbf{T}_i \in \mathbb{R}^{1 \times d_t}$ and the caption bank $\mathbf{C} \in \mathbb{R}^{L \times M \times d_t}$, yielding,
\begin{align}
    \mathbf{R}_{i} &= \frac{\mathbf{C} \cdot \mathbf{T}_{i}^\top}{ \|\mathbf{C}\|\|\mathbf{T}_{i}\|},
\end{align}
where $\mathbf{R}_i \in \mathbb{R}^{L \times M}$ stores the pairwise similarities.
Then an attention weights $\mathbf{A}_i \in \mathbb{R}^{L \times M}$ is calculated to construct a weighted sum of the similarities, yielding the semantic matching probabilities
$\mathbf{p}_i^{\text{sem}} \in \mathbb{R}^{L}$ for the $i$-th segment,
\begin{align}
    \mathbf{A}_{i} &= softmax(\mathbf{R}_i), \\
    \mathbf{p}_i^{\text{sem}} &= softmax\left( (\mathbf{A}_i \odot \mathbf{R}_i) \cdot \mathbf{1}_M \right)
\end{align}
where $\odot$ denotes the element-wise (Hadamard) product between two matrices of the same shape, and $\mathbf{1}_M \in \mathbb{R}^{M \times 1}$ is an all-ones vector used to aggregate the weighted similarities along the caption dimension.
To effectively train the DES using $\mathbf{p}_i^{\text{sem}}$, we focus exclusively on informative segments. Specifically, we select $K$ most anomalous ones by ranking all available segments based on their scores determined by the normal expert $E_{\text{norm}}$. 
The indices of these anomaly segments are
stored in the subset $\mathcal{K} \subseteq \{1, \dots, T\}$.
Then, the semantic matching probability $\mathbf{p}_{i}^{\text{sem}}, i \in \mathcal{K}$ is used to guide the expert assignment, by aligning with the corresponding selection probability $\mathbf{p}_{i}$ of DES.
Thus, we introduce the Semantic Alignment Loss (SAL),
\begin{align}
\mathcal{L}_{\text{SAL}} &= \frac{1}{K} \sum_{i \in \mathcal{K}} \mathbf{p}_{i}^{\text{sem}} \log \left( \frac{\mathbf{p}_{i}^{\text{sem}}}{\mathbf{p}_{i}} \right).
\end{align}

Noting that the SAL is applied only during the first $\xi$ training iterations as a warm-up for stable training. Thus, the final objective combines the MIL loss with the SAL as,
\begin{equation}
\label{for:stage2}
    \mathcal{L}_{\text{Refine}} = \mathcal{L}_{\text{MIL}} + \beta \mathcal{L}_{\text{SAL}},
\end{equation}
where $\beta$ is a hyperparameter balancing the two terms, and it is set to 0 after $\xi$ iterations. 
This helps the DES to estiblish a good initialization by learning semantically meaningful expert selection based on caption similarity. 
After the warm-up phase, the training continues with the standard MIL loss solely to avoid over-constraining the routing behavior. 

\subsection{Inference}
\label{sec:inference}
During inference, for the $i$-th segment in each video $\mathcal{V}$, 
the unified representation $\mathbf{X}_i$ is obtained by the proposed DAI module. 
It is then passed to the DES that estimates the selection probability $\mathbf{p}_i$. 
Finally, $K$ activated anomaly experts are selected based on $\mathbf{p}_i$, and their outputs are aggregated with that of a normal expert to compute the final anomaly score (Eq.~\ref{for:anomaly_score_moe}).
This inference pipeline highlights the modular and flexible nature of FlexVAD, where dynamic expert selection enables adaptive anomaly scoring tailored to diverse anomaly types.

\section{Experiments}

\begin{table}[!t]
\footnotesize
\caption{Performance comparison of state-of-the-art methods on UCF-Crime (AUC\%).}
\label{tab:ucf-table}
\centering
\renewcommand{\arraystretch}{1.2} 
\begin{tabular}{ccccc} 
    \toprule
    \toprule
    Method & Source & Feature & \multicolumn{2}{c}{AUC$_{all}$ \quad AUC$_{abn}$} \\ 
    \midrule
    \midrule
    RTFM~\cite{tian2021weakly} & ICCV '21 & I3D & 84.30 & - \\
    RTFM$^{\dagger}$~\cite{tian2021weakly} & ICCV '21 & CLIP & 85.66 & 63.86 \\
    UR-DMU~\cite{zhou2023dual} & AAAI '23 & I3D & 86.97 & - \\
    UR-DMU$^{\dagger}$~\cite{zhou2023dual} & AAAI '23 & CLIP & 86.54 & 69.95 \\
    TEVAD~\cite{chen2023tevad} & CVPR '23 & I3D & 84.9 & - \\
    TEVAD$^{\dagger}$~\cite{chen2023tevad} & CVPR '23 & CLIP & 87.19 & 68.69 \\
    CLIP-TSA~\cite{joo2023clip} & ICIP '23 & CLIP & 87.58 & - \\
    Wu \textit{et al.}~\cite{wu2023open} & CVPR '24 & CLIP & 86.40 & - \\
    TPWNG~\cite{yang2024text} & CVPR '24 & CLIP & 87.79 & - \\
    PEL4VAD~\cite{pu2024learning} & TIP '24 & I3D & 86.76 & - \\
    VadCLIP~\cite{wu2024vadclip} & AAAI '24 & CLIP & 88.02 & \underline{70.23} \\
    STPrompt~\cite{wu2024weakly} & ACMMM '24 & CLIP & \underline{88.10} & - \\
    PLOVAD~\cite{xu2025plovad} & TCSVT '25 & CLIP & 87.06 & - \\
    MTVM~\cite{huang2025multimodal} & TMM '25 & CLIP & 87.80 & - \\
    DE-Net~\cite{zhang2025dynamic} & TNNLS '25 & CLIP & 87.86 & - \\
    Ours & - & CLIP & \textbf{88.71} & \textbf{71.88} \\
    \bottomrule
    \bottomrule
    \multicolumn{5}{l}{\footnotesize $^{\dagger}$Results reproduced using the CLIP features.} 
\end{tabular}
\end{table}

\subsection{Datasets and Evaluation Metric}
We conduct experiments on UCF-Crime~\cite{sultani2018real}, XD-Violence~\cite{wu2020not}, and UBnormal~\cite{acsintoae2022ubnormal} to comprehensively assess performance across real-world and synthetic scenarios in both closed-set and open-set settings.

\begin{table}[!t]
\footnotesize
\caption{Performance comparison of state-of-the-art methods on XD-Violence (AP\%).}
\label{tab:xd-table}
\centering
\renewcommand{\arraystretch}{1.2}
\begin{tabular}{cccc}
    \toprule
    \toprule
    Method & Source & Feature & AP \\
    \midrule
    RTFM~\cite{tian2021weakly} & ICCV '21 & I3D & 77.81 \\
    RTFM$^{\dagger}$~\cite{tian2021weakly} & ICCV '21 & CLIP & 78.27 \\
    TEVAD~\cite{chen2023tevad} & CVPR '23 & I3D & 79.80 \\
    TEVAD$^{\dagger}$~\cite{chen2023tevad} & CVPR '23 & CLIP & 80.64 \\
    CLIP-TSA~\cite{joo2023clip} & ICIP '23 & CLIP & 82.17 \\
    UR-DMU~\cite{zhou2023dual} & AAAI '23 & CLIP & 81.66 \\
    UR-DMU$^{\dagger}$~\cite{zhou2023dual} & AAAI '23 & CLIP & 83.63 \\
    Wu \textit{et al.}~\cite{wu2023open} & CVPR '24 & CLIP & 66.53 \\
    TPWNG~\cite{yang2024text} & CVPR '24 & CLIP & 83.68 \\
    VadCLIP~\cite{wu2024vadclip} & AAAI '24 & CLIP & 84.51 \\
    ITC~\cite{liu2024injecting} & TIP '24 & CLIP & 85.45 \\
    PEL4VAD~\cite{pu2024learning} & TIP '24 & I3D & 85.59 \\
    MTVM~\cite{huang2025multimodal} & TMM '25 & CLIP & 85.13 \\
    AVCL~\cite{meng2025audio} & TMM '25 & I3D & 83.98 \\
    DE-Net~\cite{zhang2025dynamic} & TNNLS '25 & CLIP & \underline{86.13} \\
    Ours & - & CLIP & \textbf{86.69} \\
    \bottomrule
    \bottomrule
    \multicolumn{4}{l}{\footnotesize $^{\dagger}$Results reproduced using the CLIP features.}
\end{tabular}
\end{table}

\subsubsection{Closed-set Datasets}
UCF-Crime features 13 anomaly categories captured from real-world surveillance. It comprises 1,610 weakly labeled training videos and 290 test videos with frame-level annotations.
XD-Violence is a large-scale dataset sourced from diverse channels (e.g., movies, games), spanning 6 anomaly categories. It contains 3,954 training videos with video-level labels and 800 test videos with frame-level labels.

\subsubsection{Open-set Datasets}
UBnormal~\cite{acsintoae2022ubnormal} is utilized for synthetic open-set evaluation, providing 6 abnormal categories for training and 13 distinct ones for testing. 
For UCF-Crime and XD-Violence, we adopt standard base/novel splits following~\cite{li2025anomize,wu2024open}. 
To further evaluate generalization across diverse semantics, we employed an LLM to cluster UCF-Crime categories into semantically coherent groups. 
Finally, to assess cross-domain robustness, we train FlexVAD on XD-Violence and test on a disjoint subset of UCF-Crime comprising anomaly types absent from the training domain (i.e., ``Assault'', ``Arson'', ``Robbery'', ``Vandalism'', and ``Arrest''). 
Detailed configurations and category partitions for all these settings are provided in the Supplementary Material.





\subsubsection{Evaluation Metric}
To quantify performance, we adopt metrics tailored to each dataset’s characteristics. For UCF-Crime and UBnormal, we use frame-level Area Under the Curve (AUC), following Tao et al.~\cite{tao2024feature} and Chen et al.~\cite{chen2023tevad}. 
For XD-Violence, we adopt average precision (AP) as the metric, consistent with previous studies~\cite{chen2023tevad, wu2024vadclip}, given its focus on anomaly classification. 

\begin{table}[!t]
    \footnotesize
    \caption{Performance comparison of state-of-the-art methods on UBnormal (AUC \%).}
    \label{tab:ub-table}
    \centering
    \renewcommand{\arraystretch}{1.2}
    \begin{tabular}{cccc}
        \toprule
        \toprule
        Method & Source & Feature & AUC \\
        \midrule
        Sultani et al.~\cite{sultani2018real} & CVPR '18 & CLIP & 53.23 \\
        Wu et al.~\cite{wu2020not} & ECCV '20 & CLIP & 53.70 \\ 
        UR-DMU~\cite{zhou2023dual} & AAAI '23 & CLIP & 59.91 \\
        RTFM~\cite{tian2021weakly} & ICCV '21 & CLIP & 60.94 \\ 
        VadCLIP~\cite{wu2024vadclip} & AAAI '24 & CLIP & 62.32 \\
        OPVAD~\cite{wu2024open} & CVPR '24 & CLIP & 62.94 \\
        STPrompt~\cite{wu2024weakly} & ACMMM '24 & CLIP & 63.98 \\
        PLOVAD~\cite{xu2025plovad} & TCSVT '25 & CLIP & \underline{64.35} \\
        Ours & - & CLIP & \textbf{65.59} \\
        \bottomrule
        \bottomrule
    \end{tabular}
\end{table}
\subsection{Implementation Details}
We utilize a frozen CLIP (ViT-B/16) for visual feature extraction. 
Following TEVAD~\cite{chen2023tevad}, segment captions are generated using SwinBERT~\cite{lin2022swinbert} and encoded using SimCSE~\cite{gao2021simcse}.
The number of selected experts $K$ is set to 3 for UCF-Crime/XD-Violence and 1 for UBnormal, or adaptively adjusted for open-set settings. 
Detailed network architectures (e.g., layer dimensions), dataset-specific hyperparameters (e.g., $\theta, \beta$), and training configurations are provided in the Supplementary Material.


\subsection{Comparisons with State-of-the-Art Methods}
Ensuring consistency with our feature choice, we also report the reproduced results with CLIP features for some compared methods (RTFM~\cite{tian2021weakly}, TEVAD~\cite{chen2023tevad} and UR-DMU~\cite{zhou2023dual}) originally using I3D features. 

The best and second-best results in each column are highlighted with bold and underlined text, respectively, for clarity.

\subsubsection{Closed-Set Performance}
Tables~\ref{tab:ucf-table} and~\ref{tab:xd-table} present the comparison with state-of-the-art methods. 
On UCF-Crime, FlexVAD achieves a leading AUC$_{\text{all}}$ of 88.71\%, surpassing STPrompt~\cite{wu2024weakly} (88.10\%) and VadCLIP~\cite{wu2024vadclip} (88.02\%). Notably, open-set oriented methods like PLOVAD~\cite{xu2025plovad} (87.06\%) and MTVM~\cite{huang2025multimodal} (87.80\%) lag behind, highlighting the challenge of balancing open-set generalization with closed-set specialization.

On XD-Violence, our method sets a new state-of-the-art with an AP of 86.69\%, outperforming the recent DE-Net~\cite{zhang2025dynamic} (+0.56\%) and MTVM~\cite{huang2025multimodal} (+1.56\%). These consistent gains across datasets confirm the robustness of our architecture.

Furthermore, FlexVAD significantly improves upon its baseline TEVAD~\cite{chen2023tevad} (e.g., +6.05\% AP on XD-Violence) by replacing simple feature fusion with our proposed DAI and MoAE modules. Unlike VadCLIP, which relies on fixed label-derived prompts, FlexVAD leverages richer semantic context from dynamic captions, leading to more precise anomaly scoring.

\begin{table}[!t]
    \footnotesize
    \caption{Performance comparison of state-of-the-art open-set methods on UCF-Crime-OS (AUC \%) and XD-Violence-OS (AP \%) in Open-set setting.}
    \label{tab:op-ucf-xd-table}
    \centering
    \renewcommand{\arraystretch}{1.2}
    \begin{tabular}{cccc}
        \toprule
        \toprule
        Method & Source & UCF-Crime & XD-Violence \\
        \midrule
        Sultani et al.~\cite{sultani2018real} & CVPR '18 & 78.25 & 52.26 \\
        Wu et al.~\cite{wu2020not} & ECCV '20 & 82.24 & 55.43 \\ 
        UR-DMU~\cite{zhou2023dual} & AAAI '23 & 85.14 & 63.90 \\
        RTFM~\cite{tian2021weakly} & ICCV '21 & 84.47 & 58.99 \\
        TEVAD~\cite{chen2023tevad} & CVPR '23 & 86.55 & 61.95 \\
        OPVAD~\cite{wu2024open} & CVPR '24 & 86.40 & 66.53 \\
        PLOVAD~\cite{xu2025plovad} & TCSVT '25 & \underline{86.78} & - \\
        Anomize~\cite{li2025anomize} & CVPR '25 & 84.49 & \textbf{69.31} \\
        Ours & - & \textbf{86.83} & \underline{68.08} \\
        \bottomrule
        \bottomrule
    \end{tabular}
\end{table}

\subsubsection{Open-Set Performance}
Table~\ref{tab:ub-table} reports results on the UBnormal benchmark. 
FlexVAD achieves a state-of-the-art AUC of 65.59\%, significantly surpassing recent open-set methods like PLOVAD (+1.24\%) and STPrompt (+1.61\%). 
The sharp performance drop of closed-set baselines (e.g., Sultani, RTFM) in this setting further validates the necessity of our semantic generalization mechanism for unseen anomalies.

Table~\ref{tab:op-ucf-xd-table} details the performance on UCF-Crime-OS and XD-Violence-OS. 
On UCF-Crime-OS, FlexVAD ranks first with an AUC of 86.83\%, outperforming OPVAD (+0.43\%) and Anomize (+2.34\%). 
On XD-Violence-OS, we secure a competitive second place (68.08\% AP), surpassing OPVAD by 1.55\%. 
While Anomize shows a slight advantage on the short, action-focused clips of XD-Violence due to its dual-stream design, FlexVAD's superior performance on the untrimmed, complex videos of UCF-Crime-OS (86.83\% vs. 84.49\%) highlights its robustness in handling diverse temporal dynamics and scene contexts.

\begin{figure*}[!tp]
    \centering    
    \includegraphics[width=\linewidth]{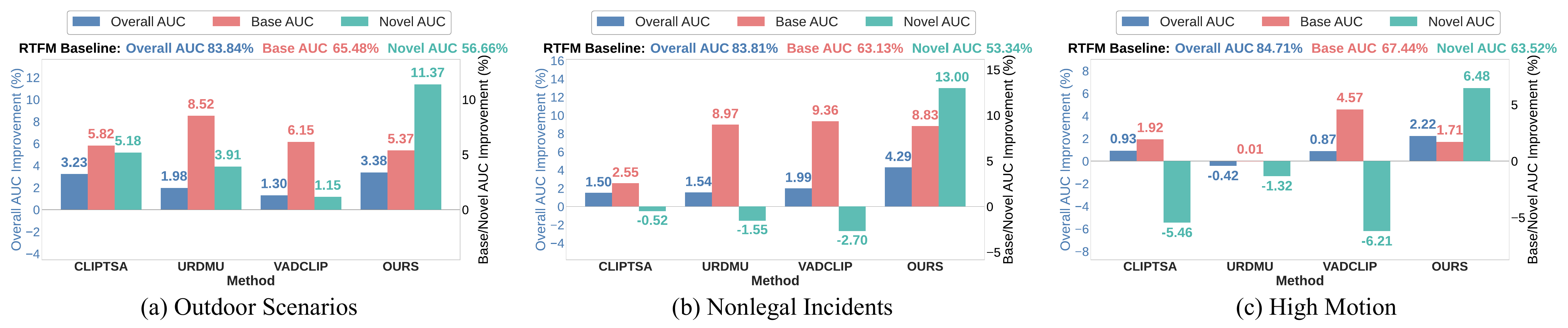}
    
    \vspace{0.3em}

    \includegraphics[width=\linewidth]{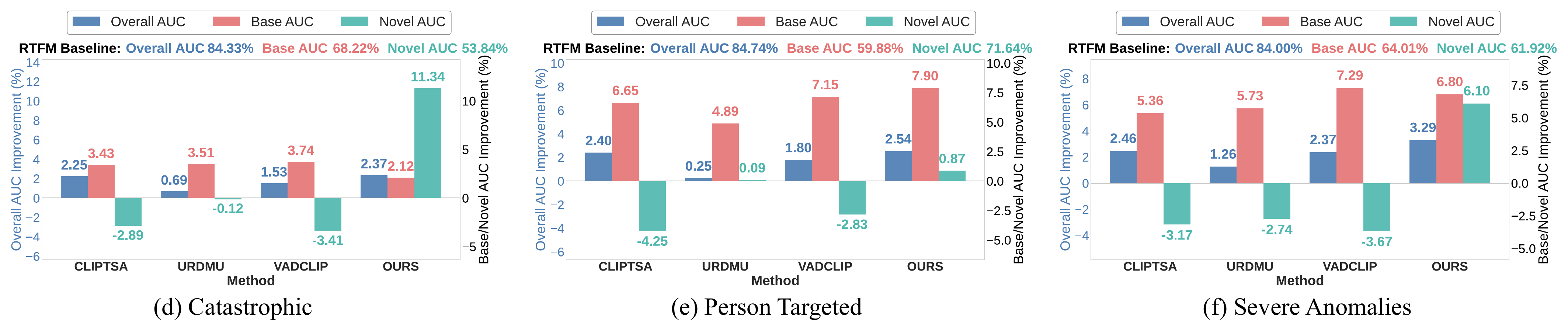}
    
    \caption{
    Performance comparison on UCF-Crime open-set setting across six semantically coherent groupings generated by an LLM. 
    Each subfigure illustrates the performance improvement relative to the RTFM baseline in terms of Overall, Base, and Novel AUC.
    Dual-axis plots are used to visualize metric variations.}
    \label{fig:openset_performance}
\end{figure*}

To verify that FlexVAD's performance is not an artifact of specific splits, we evaluate it across six distinct semantic groupings in Fig.~\ref{fig:openset_performance}. 
Our method consistently outperforms baselines in all settings, confirming its robustness to diverse open-set configurations.

\begin{table}[!t]
    \centering
    \scriptsize 
    \caption{Cross-dataset open-set performance on XD-Violence (Base) and UCF-Crime (Novel).}
    \label{tab:cross_dataset_performance}
    \renewcommand{\arraystretch}{1.2}
    \setlength{\tabcolsep}{3.5pt} 
    \begin{tabular}{lcccccc}
        \toprule
        \toprule
        \multirow{2}{*}{Model} & \multicolumn{2}{c}{All} & \multicolumn{2}{c}{Base} & \multicolumn{2}{c}{Novel} \\
        \cmidrule(lr){2-3} \cmidrule(lr){4-5} \cmidrule(lr){6-7}
        & AP & AUC & AP & AUC & AP & AUC \\
        \midrule
        TEVAD$^{\dagger}$~\cite{chen2023tevad} & 79.43 & 93.47 & 80.64 & 94.13 & \underline{48.35} & 68.64 \\
        UR-DMU$^{\dagger}$~\cite{zhou2023dual} & 81.75 & 93.88 & 83.63 & \underline{94.84} & 39.69 & 60.17 \\
        VadCLIP~\cite{wu2024vadclip} & \underline{83.14} & \underline{93.95} & \underline{84.51} & 94.68 & 45.76 & \underline{69.91} \\
        Ours & \textbf{85.36} & \textbf{94.13} & \textbf{86.69} & \textbf{94.94} & \textbf{51.25} & \textbf{71.72} \\
        \bottomrule
        \bottomrule
        \multicolumn{4}{l}{\footnotesize $^{\dagger}$Results reproduced using the CLIP features.}
    \end{tabular}
\end{table}

\begin{table}[!ht]
    \centering
    \footnotesize
    \caption{Ablation study on DES type and the number of activated experts ($K$) on UCF-Crime and XD-Violence.}
    \label{tab:router_design_ablation}
    \renewcommand{\arraystretch}{1.2}
    \begin{tabular}{lccc}
        \toprule
        \toprule
        \multirow{2}{*}{Type} & \multicolumn{2}{c}{UCF-Crime} & XD-Violence \\
        \cmidrule(lr){2-3} \cmidrule(lr){4-4}
        & AUC & AUC$_{\text{abn}}$ & AP \\
        \midrule
        FEA & 88.50 & 71.46 & 83.80 \\
        \midrule
        TES ($K = 1$) & 88.53 & 71.21 & 85.09 \\
        TES ($K = 2$) & 88.69 & 71.78 & 85.28 \\
        TES ($K = 3$) & \textbf{88.71} & \textbf{71.88} & \textbf{86.69} \\
        TES ($K = 4$) & 88.52 & 71.59 & 85.82 \\
        TES ($K = 5$) & 88.60 & 71.49 & 85.92 \\
        \bottomrule
        \bottomrule
    \end{tabular}
\end{table}

\begin{table}[!t]
    \centering
    \footnotesize
    \caption{Ablation study on the Dual-Attention Integration Module in UCF-Crime and XD-Violence.}
    \label{tab:attention_ablation}
    \renewcommand{\arraystretch}{1.2}
    \begin{tabular}{ccc ccc}
        \toprule
        \toprule
        \multicolumn{3}{c}{Attention Modules} & \multicolumn{2}{c}{UCF-Crime} & XD-Violence \\
        \cmidrule(lr){1-3} \cmidrule(lr){4-5} \cmidrule(lr){6-6}
        V-to-T & T-to-V & Self & AUC & AUC$_{\text{abn}}$ & AP \\
        \midrule
        & & & 87.67 & 70.61 & 82.99 \\
        \midrule
        \checkmark & & & 87.70 & 69.46 & 84.73 \\
        & \checkmark & & 88.01 & 70.89 & 85.37 \\
        & & \checkmark & 87.76 & 69.81 & 83.55 \\
        \midrule
        \checkmark & \checkmark & & 88.04 & 71.54 & 82.87 \\
        \checkmark & & \checkmark & 88.41 & 71.60 & 84.97 \\
        & \checkmark & \checkmark & 87.94 & 70.79 & 84.98 \\
        \midrule
        \checkmark & \checkmark & \checkmark & \textbf{88.71} & \textbf{71.88} & \textbf{86.69} \\
        \bottomrule
        \bottomrule
    \end{tabular}
\end{table}


\begin{figure*}[!t]
    \centering    
    \subfloat{
        \includegraphics[width=\linewidth]{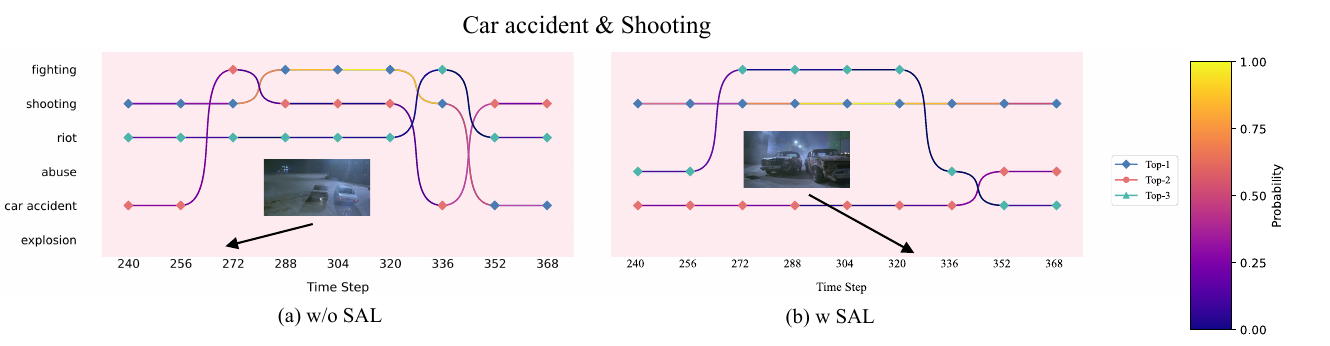}
    }

    \vspace{-1.5em} 
    
    \subfloat{
        \includegraphics[width=\linewidth]{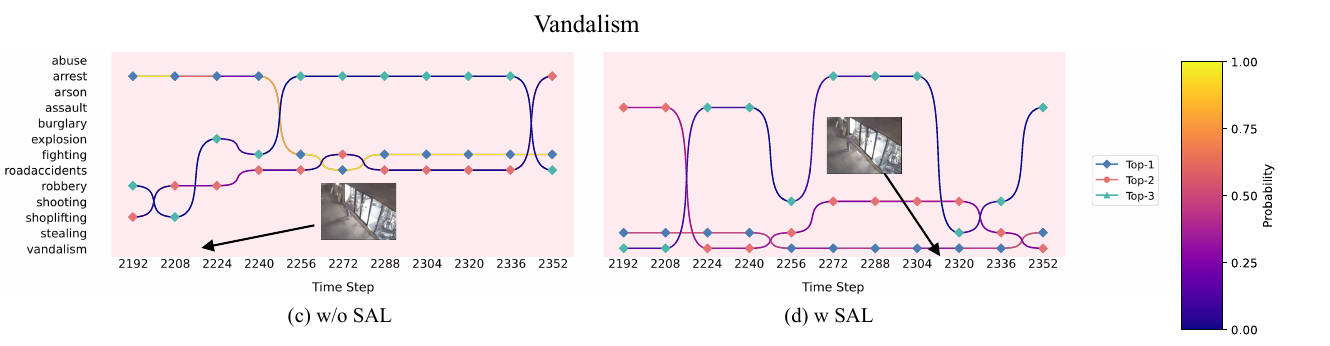}
    }
    
    \caption{
    Visualization of expert selection on UCF-Crime and XD-Violence. 
    Pink regions denote ground-truth anomalies. 
    Left vs. Right panels compare the top-3 expert routing \textit{without} and \textit{with} $\mathcal{L}_{\text{SAL}}$, respectively. 
    Line colors indicate the softmax probability of expert assignment.
    }
    \label{fig:expert_kl}
\end{figure*}

Finally, Table~\ref{tab:cross_dataset_performance} evaluates cross-domain generalization under three settings: \textit{Base} (seen training domain), \textit{Novel} (unseen target domain), and \textit{All} (combined).
Our method consistently outperforms baselines across all metrics, notably achieving a +5.49\% AP gain over VadCLIP in the challenging \textit{Novel} setting.
Unlike memory-based methods (e.g., UR-DMU) that degrade significantly due to reliance on stored base-domain prototypes, FlexVAD maintains robustness, confirming its superior ability to generalize to entirely new domains and anomaly types.

\subsection{Ablation Studies}
In this subsection, we conduct comprehensive ablation experiments to assess the impact of the core components in our proposed FlexVAD.
Additional analyses—including sensitivity analysis on open-set splits, the impact of SAL on expert selection accuracy, loss function variants, the scaling factor $\alpha$, and details on categorized caption bank generation—are provided in the Supplementary Material.

\subsubsection{DES Design}
We compare our Top-$K$ Expert Selection (TES) against the Full Expert Aggregation (FEA) utilized in recent MoE architectures~\cite{lin2024moe}. 
As shown in Table~\ref{tab:router_design_ablation}, TES outperforms FEA in most cases. Particularly on XD-Violence, TES achieves a +2.89\% AP gain over FEA. Since XD-Violence contains short, dense and diverse action clips, selectively activating the most relevant experts might help reduce the noise from irrelevant patterns.

\begin{table}[!t]
    \centering
    \footnotesize
    \caption{Impact of Semantic Alignment Loss (SAL) on performance.}
    \label{tab:kl_ablation}
    \renewcommand{\arraystretch}{1.2}
    \begin{tabular}{lccc}
        \toprule
        \toprule
        \multirow{2}{*}{Configuration} & \multicolumn{2}{c}{UCF-Crime} & XD-Violence \\
        \cmidrule(lr){2-3} \cmidrule(lr){4-4}
        & AUC & AUC$_{\text{abn}}$ & AP \\
        \midrule
        w/o SAL & 88.57 & 71.64 & 86.01 \\
        w/ SAL  & \textbf{88.71} & \textbf{71.88} & \textbf{86.69} \\
        \bottomrule
        \bottomrule
    \end{tabular}
\end{table}

Noting that, although performance slightly fluctuates, all variants of different $K$ remain competitive, indicating that TES is relatively insensitive to the exact choice of $K$.
The best results are observed at $K = 3$, which offers a favorable trade-off between accuracy and computational cost. Compared to FEA, TES avoids full expert activation, improving efficiency while preserving expert diversity.

\begin{figure*}[!t]
    \centering
    \subfloat{
        \includegraphics[width=0.31\linewidth]{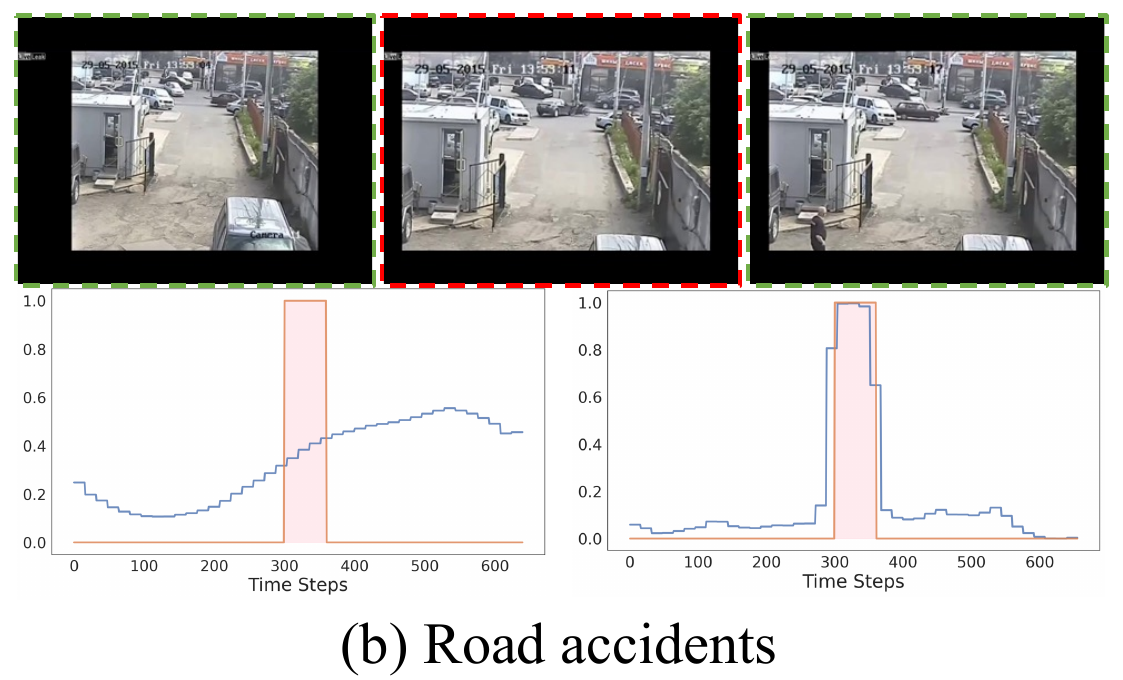}
    }
    \hfill
    \subfloat{
        \includegraphics[width=0.31\linewidth]{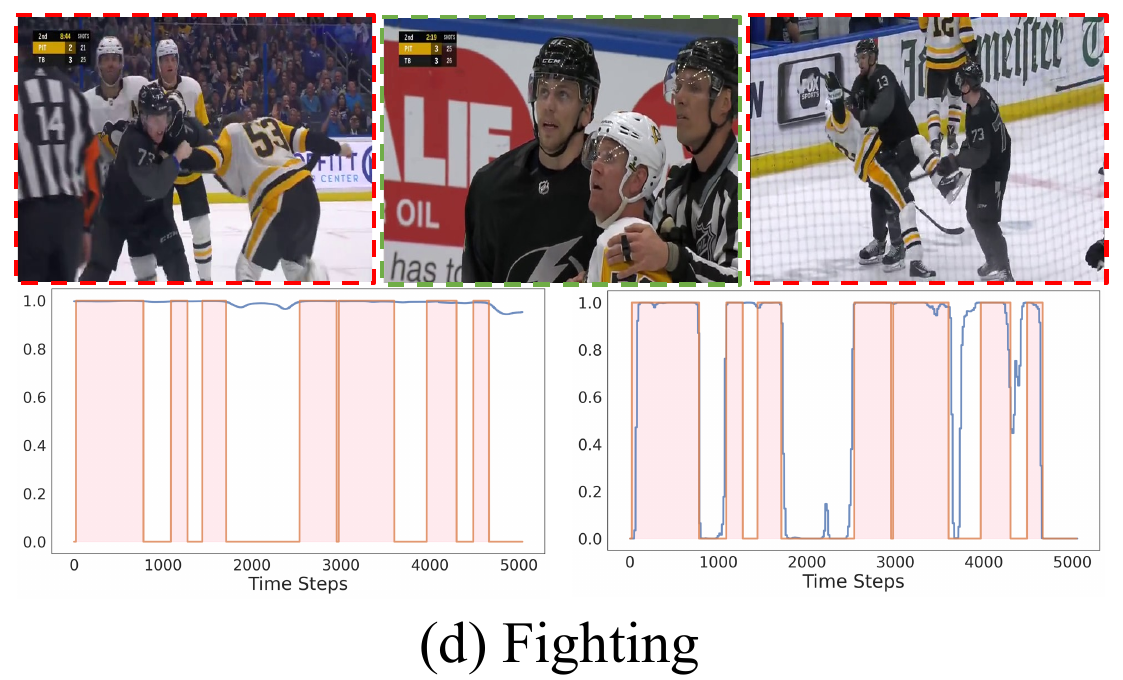}
    }
    \hfill
    \subfloat{
        \includegraphics[width=0.31\linewidth]{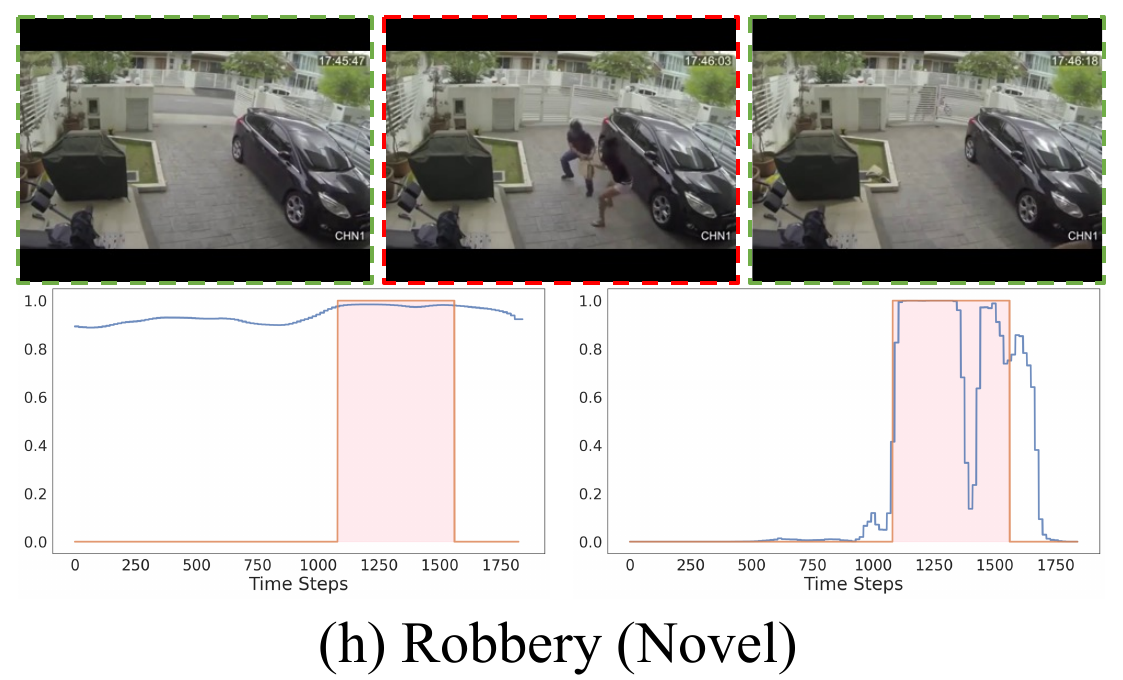}
    }

    \vspace{0.15em}

    \subfloat{
        \includegraphics[width=0.31\linewidth]{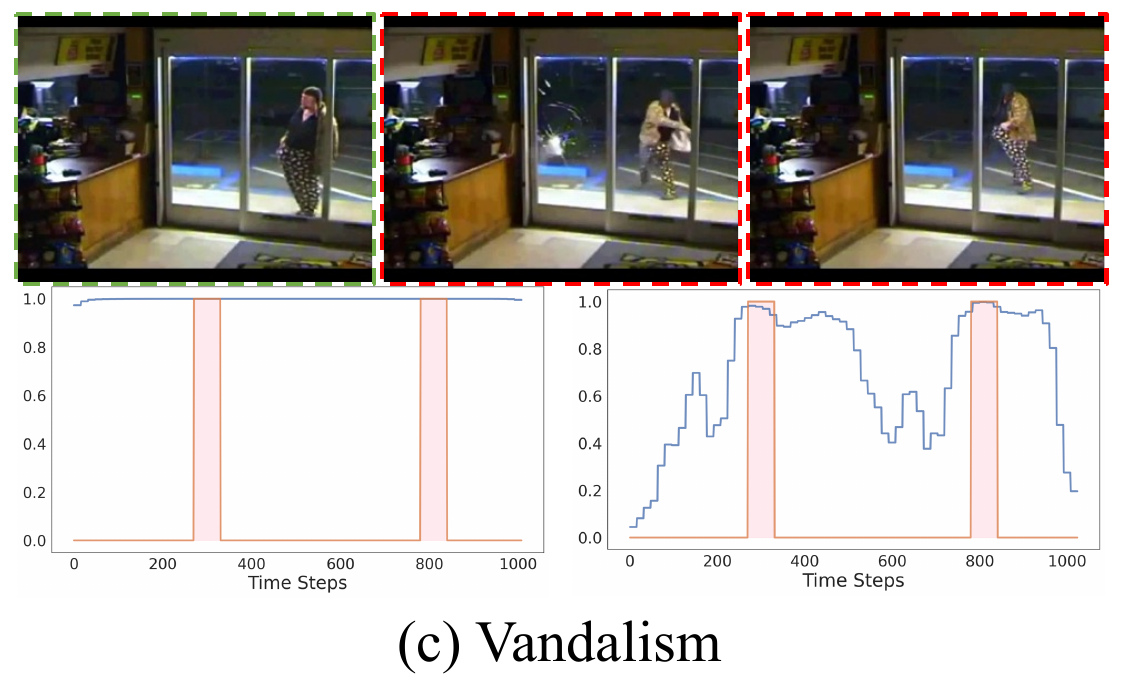}
    }
    \hfill
    \subfloat{
        \includegraphics[width=0.31\linewidth]{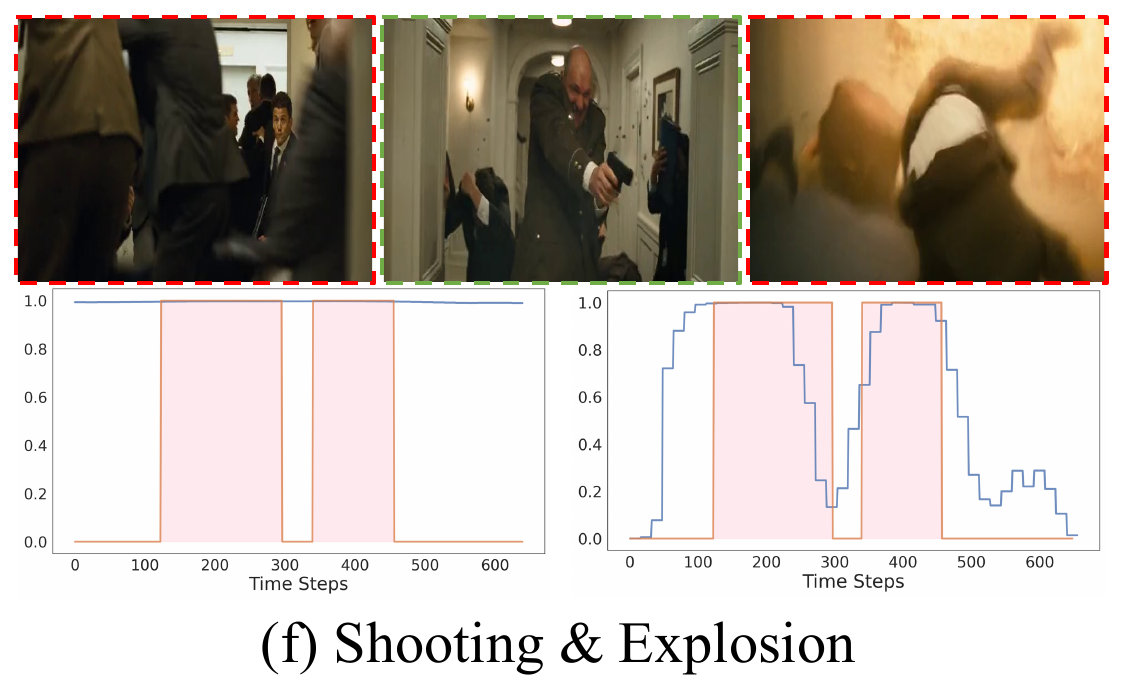}
    }
    \hfill
    \subfloat{
        \includegraphics[width=0.31\linewidth]{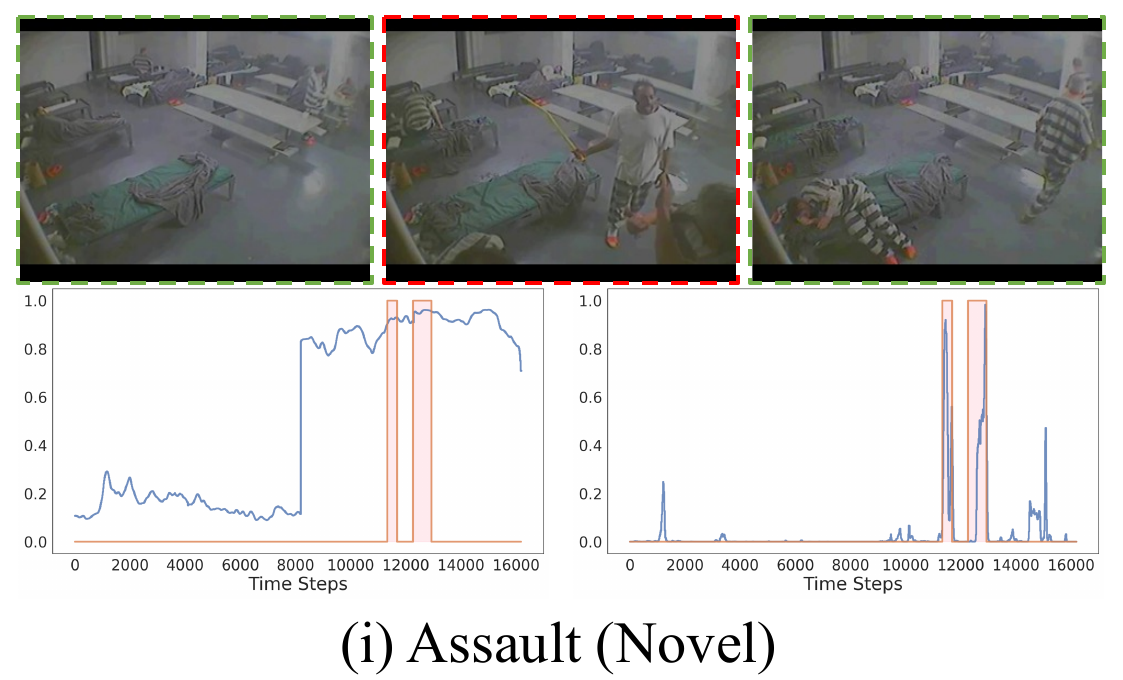}
    }

    \caption{
    Visualization of anomaly scores organized by dataset. 
    \textbf{Left Column:} UCF-Crime (Closed-set). 
    \textbf{Middle Column:} XD-Violence (Closed-set). 
    \textbf{Right Column:} Open-set setting (Novel anomalies from UCF-Crime unseen during training).
    In each plot, the left curve represents VadCLIP~\cite{wu2024vadclip}, and the right curve denotes our method. 
    Pink shaded regions indicate ground-truth anomaly segments.
    }
    \label{fig:performance}
\end{figure*}

\begin{figure*}[!t]
    \centering
    \subfloat{
        \includegraphics[width=0.48\linewidth]{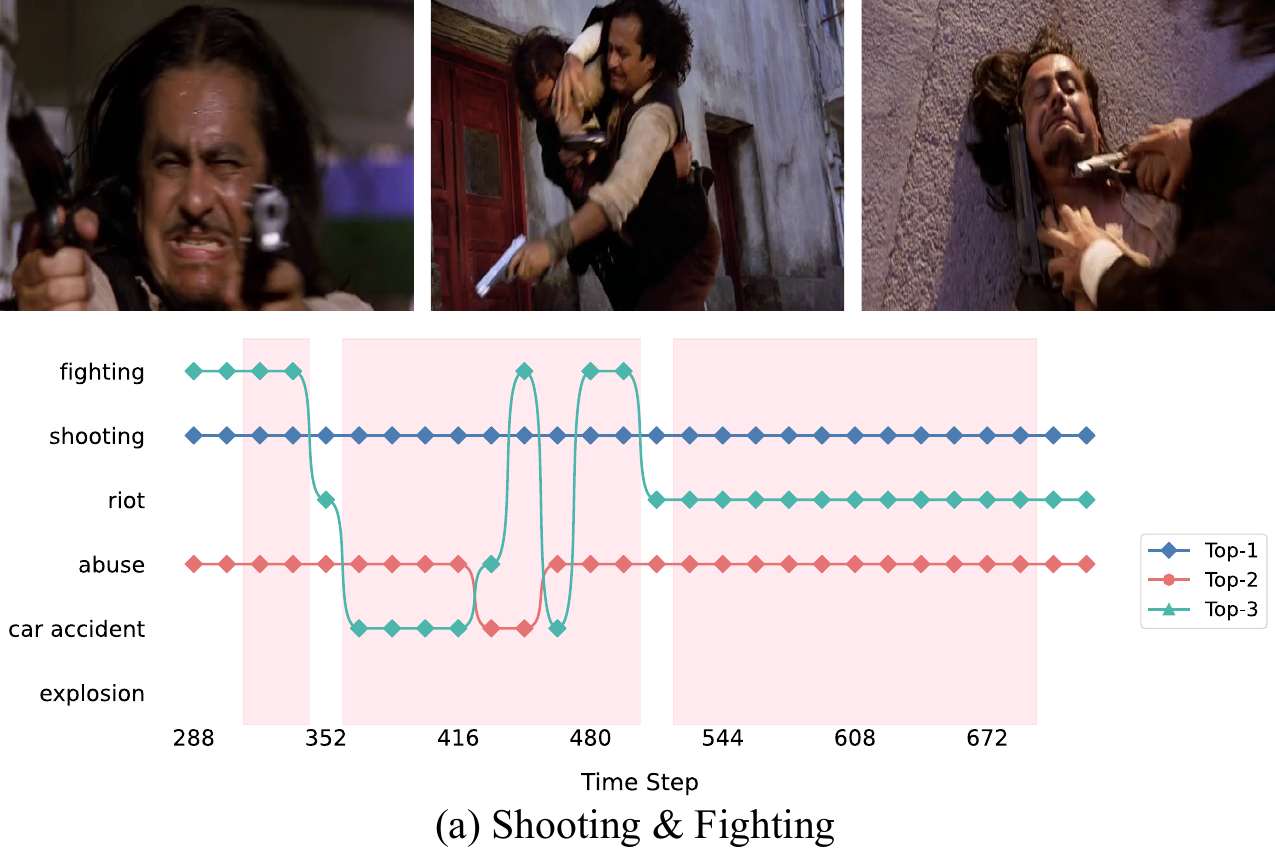}
    }
    \hfill
    \subfloat{
        \includegraphics[width=0.48\linewidth]{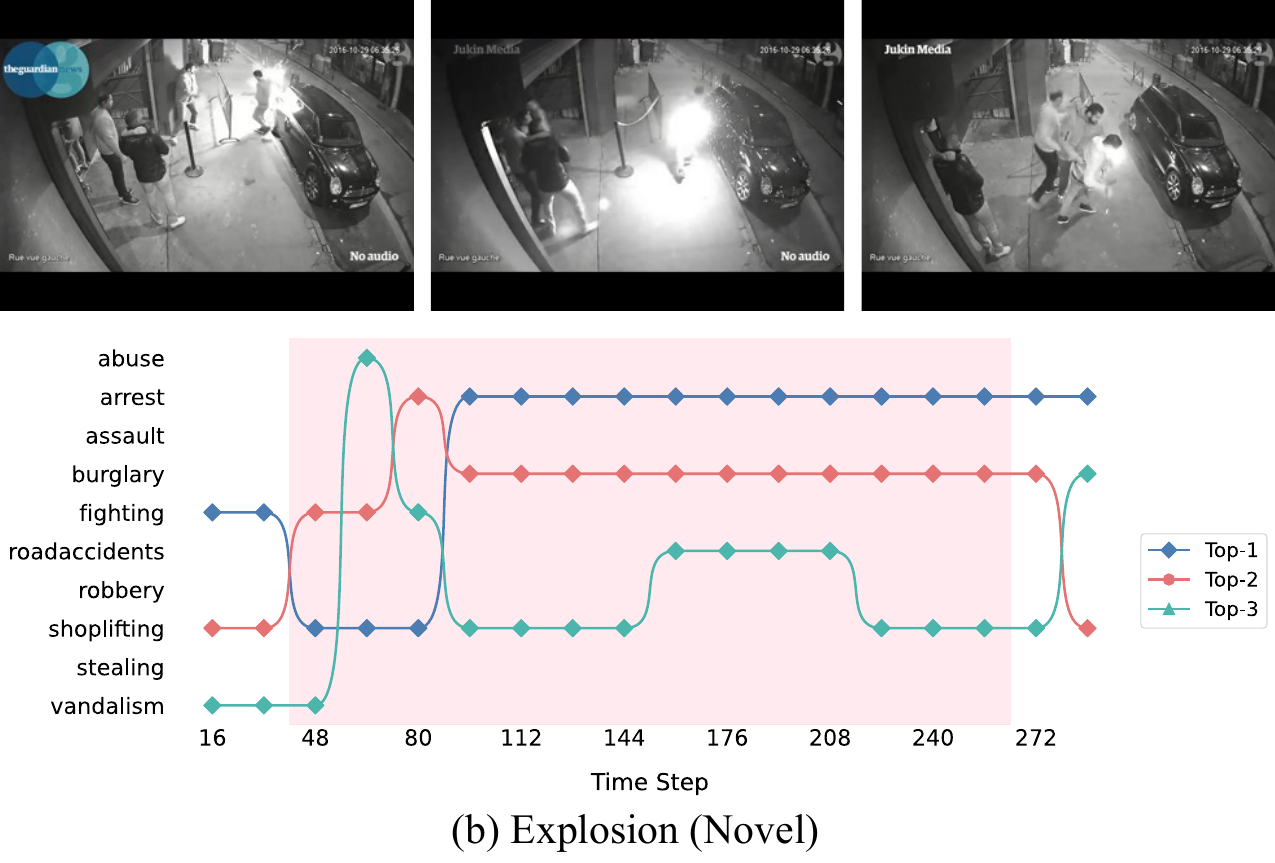}
    }
    \caption{Visualization of DES expert routing. 
\textbf{Left:} Closed-set evaluation on XD-Violence. 
\textbf{Right:} Open-set evaluation on UCF-Crime (target: ``Explosion''). 
Pink shaded regions denote ground-truth anomalies.}
    \label{fig:expert_selection_topk}
\end{figure*}


\subsubsection{Dual-Attention Integration}
Table~\ref{tab:attention_ablation} reports the ablation results for V-to-T, T-to-V, and self-attention (Self). 
Incorporating V-to-T notably improves XD-Violence AP by 1.74\%, though it decreases UCF-Crime AUC$_{\text{abn}}$ by 1.15\%. 
Similarly, Self-attention moderately enhances AUC and AP but also degrades AUC$_{\text{abn}}$, suggesting that both lack sufficient abnormal semantics in isolation. 
In contrast, T-to-V alone consistently improves all metrics (0.34\%, 0.28\%, 2.38\%), highlighting the effectiveness of textual semantics.
Furthermore, combining Self with cross-attention outperforms single setups. 
Using both V-to-T and T-to-V achieves 88.04\% AUC and 71.54\% AUC$_{\text{abn}}$, confirming the value of bidirectional interaction. 
Ultimately, the best performance is achieved when all three modules are active, validating the effectiveness of the full DAI design.


\subsubsection{Semantic Alignment Loss}
Although applied only during early training, Semantic Alignment Loss (SAL) is pivotal for performance. 
Table~\ref{tab:kl_ablation} confirms consistent gains across datasets (e.g., +0.68\% AP on XD-Violence). 
Further analysis in the Supplementary Material reveals that SAL significantly boosts Top-$K$ expert selection accuracy (e.g., +27.17\% Top-3 on XD-Violence), ensuring the selector prioritizes semantically relevant experts. 
This is visualized in Fig.~\ref{fig:expert_kl}, where SAL yields clearer expert assignments for events like ``Car accident'', significantly reducing routing ambiguity.

\subsection{Qualitative Analysis}

\subsubsection{Visualization of Anomaly Scores}
Fig.~\ref{fig:performance} provides a qualitative comparison with VadCLIP~\cite{wu2024vadclip}. 
In closed-set scenarios (Left and Middle columns), FlexVAD demonstrates superior localization, producing precise, temporally aligned scores for events like ``Road Accidents'' and ``Vandalism'' on UCF-Crime, while effectively isolating anomalies in dense XD-Violence clips. 
Crucially, the Right column highlights performance on unseen anomalies in the open-set setting. 
Unlike the baseline, FlexVAD generates significantly sharper predictions for these novel events, accurately capturing their boundaries and confirming its robust generalization capability.

\subsubsection{Visualization of DES Selection}
Fig.~\ref{fig:expert_selection_topk} visualizes the dynamic expert routing process. 
In the closed-set scenario (a), DES accurately disentangles complex events by assigning the ``Shooting'' expert as the top-1 choice while simultaneously activating ``Fighting'' and ``Abuse'' experts, proving its capability in handling overlapping anomalies. 
Crucially, in the open-set setting (b) where ``Explosion'' is unseen during training, DES adaptively routes different segments to existing experts such as ``Abuse'', ``Fighting'', and ``Arrest'' as the event unfolds. 
This illustrates how the model combines known experts to interpret different segments of an unseen event.



\section{Conclusion}
In this paper, we tackle the challenge of robust generalization in weakly supervised video anomaly detection (WSVAD) across both closed-set and open-set scenarios. We propose a two-stage framework that combines multi-modal fusion with a dynamic multi-expert architecture and a learned router. Extensive experiments on UCF-Crime, XD-Violence, and UBnormal show state-of-the-art results. Moreover, the method generalizes effectively to novel and unseen anomaly types, addressing a central limitation of prior WSVAD approaches and indicating strong potential for real-world deployment.

\bibliographystyle{IEEEtran}
\bibliography{reference}

\end{document}